\pdfoutput=1
\documentclass[12pt]{article}

\usepackage[letterpaper,left=1.03in,right=1.03in,top=0.82in,bottom=0.85in]{geometry}
\usepackage{amsmath,amssymb,amsthm,mathtools,bm,mathrsfs}
\usepackage{aliascnt}
\usepackage{booktabs,array,multirow,tabularx}
\usepackage{enumitem}
\usepackage{algorithm}
\usepackage[noend]{algpseudocode}
\makeatletter
\renewcommand{\theHALG@line}{\thealgorithm.\arabic{ALG@line}}
\makeatother
\usepackage[square,authoryear]{natbib}
\usepackage{microtype}
\usepackage{xcolor}
\usepackage{hyperref}
\hypersetup{pdfauthor={}}
\usepackage[nameinlink,capitalize,noabbrev]{cleveref}
\usepackage{setspace}
\setlist[itemize]{leftmargin=1.7em,itemsep=0.15em,topsep=0.3em}
\setlist[enumerate]{leftmargin=1.9em,itemsep=0.18em,topsep=0.3em}

\newtheorem{theorem}{Theorem}
\newtheorem{proposition}{Proposition}

\newtheorem*{lemma-non}{Lemma}
\newtheorem{assumption}{Assumption}

\newcommand{\E}{\mathbb E}
\newcommand{\bbP}{\mathbb P}

\newcommand{\bz}{\mathbf z}

\newcommand{\argmax}{\operatorname*{arg\,max}}
\newcommand{\argmin}{\operatorname*{arg\,min}}

\newcommand{\trans}{\mathsf T}

\newcommand{\bdelta}{\boldsymbol\delta}

\usepackage{graphicx}

\author{
    Yuwen Wang and Junhui Wang \\
    [10pt]
    Department of Statistics and Data Science \\
    Chinese University of Hong Kong 
}
\date{}
\title{Consistent Hub Community Detection in Ultra-sparse Preferential-Attachment Networks}

\begin{document}

\maketitle
\thispagestyle{plain}

\onehalfspacing
\begin{abstract}
Preferential-attachment (PA) networks are prevalent in practice where new vertices preferentially link to already well-connected hub vertices, creating power-law degree distributions. They also exhibit substantial degree heterogeneity, with both prominent hub vertices and a large number of low-degree vertices, while remaining ultra-sparse with a bounded average degree. In this paper, we consider block PA networks that incorporate community structure and generate power-law degree distributions with potentially different exponents across communities. We first show that it is almost impossible to recover community labels for all vertices in such a network, and then we propose a surprisingly simple yet efficient algorithm to recover community labels of all the hub vertices based on the empirical degree distributions of their neighbors. The algorithm achieves simultaneous exact recovery of all the hub vertices with degrees beyond a sufficiently large logarithmic threshold. A complementary information-theoretic lower bound is also established, showing that the logarithmic threshold order is necessary. The effectiveness and computational efficiency of the proposed method are further supported in the numerical experiments on various simulated networks and the GitHub social network.
\end{abstract}
\noindent\textit{Keywords:} Community detection, power law distribution, preferential attachment, scale-free network, ultra-sparse network
\newpage


\doublespacing
\section{Introduction}

Networks provide a natural representation of relational data in a wide range of applications, including social networks \citep{wolfe1997social}, biological networks \citep{barabasi2004network}, computer networks \citep{faloutsos1999power}, and economic networks \citep{acemoglu2012network}. It has attracted increasing attention from the scientific community in recent years \citep{hoff2002latent, bickel2009nonparametric, abbe2018community, rubin2022statistical,fan2022simple}, due to its rich structures and yet sparse observations.

Real-world networks often evolve through gradual growth, where existing edges influence the formation of new edges and reinforce degree heterogeneity over time \citep{leskovec2007graph}. Preferential-attachment (PA) models have been popularly employed to capture such network growth mechanism \citep{BarabasiAlbert1999,bollobas2001degree}, where vertices arrive sequentially and preferentially connect to existing vertices with higher degrees. This degree-reinforcement mechanism gives rise to the rich-get-richer phenomenon, where highly connected vertices are more likely to attract new connections, leading to substantial degree heterogeneity and often characterized by the heavy-tailed or power-law degree distributions. Another important feature of PA networks is ultra-sparsity. When each arriving vertex establishes a fixed number of connections, the number of edges grows linearly with the number of vertices, leading to an ultra-sparse network. Such degree heterogeneity and ultra-sparsity are widely observed in real-world networks, where most vertices have relatively few connections and a small fraction of vertices form high-degree hubs \citep{albert2002statistical,voitalov2019scale}. For example, the YouTube social network contains approximately 1.13 million vertices, with an average degree of only $5.3$ and a median degree of just $1$, while its maximum degree reaches $28{,}754$ \citep{yang2012defining,dong2017structural}.

Community is another prevalent structure in networks and widely studied in the literature, in which vertices belong to latent groups with distinct patterns of connectivity within and across communities \citep{newman2003structure}.  For example, social networks often contain groups of individuals with shared interests or affiliations, while biological networks may exhibit groups of vertices with related functions \citep{girvan2002community,newman2003structure}. Community detection has been studied through a variety of statistical methods, including modularity-based methods, spectral clustering, and likelihood-based estimation
\citep{bickel2009nonparametric,rohe2011spectral,abbe2018community}.
However, most aforementioned methods are developed assuming the average degree diverges at least at a logarithmic rate, and thus cannot be applicable to analyze ultra-sparse networks, not to mention the severe degree heterogeneity in PA networks. In particular, for standard stochastic block models (SBMs; \citealp{holland1983stochastic}) and degree-corrected SBMs (DCBMs; \citealp{karrer2011stochastic}) with bounded average degree, almost exact recovery is generally impossible under fixed nondegenerate parameters \citep{zhao2012consistency,abbe2018community,10.1214/17-AOS1615}. Existing studies on PA networks with community structure have primarily focused on their network properties and parameter estimation \citep{lee2015affinities,hajek2018preferential,tang2020buckley,haslegrave2025competing}. Until recently, \citet{HajekSankagiri2019} developed the a community detection algorithm for PA networks assuming that the vertex arrival order is known, and \citet{crane2024root,wang2026community} investigated community recovery from the terminal PA network under a specialized latent-tree structure.




In this paper, we propose a new community detection method for ultra-sparse PA networks, that simultaneously captures ultra-sparsity, degree heterogeneity, and community structure. More specifically, the proposed method allows networks with bounded average degree, community-specific power-law degree distributions, and a general community block structure. 
We first show that exact community recovery for the entire network is information-theoretically impossible, motivating us to focus on high-degree hub vertices. We further propose a simple yet efficient algorithm for recovering hub communities from the final network snapshot, without observing the vertex arrival order. The algorithm clusters hubs based solely on the observed degrees of their neighbors, and thus is computationally super efficient even for very large networks. Theoretically, we establish  guarantees for asymptotic hub community recovery in ultra-sparse PA networks, where a logarithmic degree threshold is necessary and sufficient for simultaneous exact community recovery of all selected hubs. The effectiveness of the proposed method is further validated through comprehensive numerical experiments on various simulated networks and a real GitHub social network.

The remainder of the paper is organized as follows. Section~\ref{sec:model-main} introduces the block PA model and establishes its sparsity, power-law degree distributions, and neighbor-degree structure. Section~\ref{sec:method-main} discusses the impossibility of global community recovery and introduces the efficient algorithm for hub community detection. Section~\ref{sec:theory-main} establishes the theoretical guarantees for hub community recovery, including the sufficient and necessary conditions for exact recovery. Section~\ref{sec:numerical} conducts simulation studies and a real-network application. Section~\ref{sec:summary} briefly summarizes the paper. Proofs of the main results are provided in the appendix, with auxiliary lemmas and their proofs collected in the online Supplementary File.

\section{Ultra-sparse PA network with communities}\label{sec:model-main}

Preferential attachment (PA) is a canonical mechanism for generating sparse scale-free networks with heterogeneous degrees and hub formation \citep{BarabasiAlbert1999,bollobas2001degree}. Specifically, let $n_0\ge 1$ and $\mathcal G_{n_0}$ be a fixed seed network on $[n_0]=\{1,\ldots,n_0\}$. Starting from $\mathcal G_{n_0}$, vertices $i=n_0+1,\ldots,n$ arrive sequentially, each creating a fixed number $m$ of edges to existing vertices and forming the network $\mathcal{G}_{i}$. Conditional on the current network, the endpoint of each new edge is selected with probability proportional to the current degree of the existing vertex. In particular, for an existing vertex $j\in [i-1]$,
\[
    \bbP(i - j\mid \mathcal{G}_{i-1})\propto d_j,
\]
where $i - j$ denotes an edge connecting vertices $i$ and $j$ and $d_j$ denotes the degree of vertex $j$ at that time. Consequently, vertices with larger accumulated degrees are more likely to receive future edges, giving rise to the rich-get-richer effect and a power-law degree distribution. Also, note that each arriving vertex creates exactly $m$ edges, the averaged degree of the terminal network remains bound, leading to an ultra-sparse network with an edge density of order $n^{-1}$.

Suppose that each vertex $i\in[n]$ belongs to one of $K$ communities, with independent latent label $z_i\in[K]$ and $\bbP(z_i=k)=\pi_k$ for each $i\in[n]$ and $k\in[K]$. Let $d_j(i-1)$ denote the degree of vertex $j$ after the arrival of vertex $i-1$ for $i>n_0$. Conditional on $\mathcal{G}_{i-1}$ and $\bz=(z_i)_{i=1}^n$, the block PA network is generated in such a way that vertex $i$ forms edges independently to the earlier vertices according to
\begin{equation}\label{eq:model-main}
    \bbP(i - j \mid\mathcal{G}_{i-1},\bz)=B_{z_i,z_j}
    \frac{d_j(i-1)+\delta_{z_j}}
    {\sum_{l<i} (d_l(i-1)+\delta_{z_l})},
\end{equation}
for any $j < i$, where $B\in(0,\infty)^{K\times K}$ is a symmetric block-affinity matrix governing attachment between communities, and $\delta_k>0$ is the baseline attractiveness of community $k$ that prevents the fraction in \eqref{eq:model-main} from degeneration. 

The block PA network generated from \eqref{eq:model-main} differs from the standard fixed-$m$ PA network in several aspects. First, edges from the arriving vertex are formed independently conditional on the past, so the number of edges created by each arriving vertex is not fixed. Second, attachment depends not only on accumulated degree but also on community structure through $B$ and the community-specific baseline $\delta_k$. Also, the parameters and seed network size of the block PA network need to be appropriately chosen so that the conditional probabilities in \eqref{eq:model-main} are legitimate for all $(i,j)$ pairs; a detailed admissibility condition is given in Appendix~S1.


We next describe some interesting properties of the block PA network generated from \eqref{eq:model-main}. Throughout, the model parameters and seed network are fixed, with $\pi_k>0$ for every $k$. 

\begin{proposition}\label{prop:density}
During the generation of the block PA network, the expected number of edges created by each arriving vertex is bounded. Moreover, let $\mathcal E_n$ denote the edge set of the terminal network, then $|\mathcal E_n|/n$ converges to a positive constant. 
\end{proposition}

Similar as the standard fixed-$m$ PA network, Proposition \ref{prop:density} implies that the block PA network is also ultra-sparse with density of order $O(n^{-1})$. This is in stark contrast to most existing network models that often require a network with density of order $O(n^{-1} \log n)$. For any two sequences of positive real numbers $\{a_d\}_{d\ge1}$ and $\{b_d\}_{d\ge1}$, we write $a_d\sim b_d$ if $a_d/b_d\to1$ as $d\to\infty$.

\begin{proposition}\label{prop:power-law}
Let $d_i(n)$ denote the degree of vertex $i$ in the terminal block PA network. 
\begin{itemize}
    \item[(a)] For each $k\in[K]$, there exist $\kappa_k\in(0,1)$ and a probability mass function $p_k$ on $\{0,1,\ldots\}$ such that for every fixed $d\ge0$,
    \begin{equation} \label{eq:degree-limit-main}
     \frac{\sum_{i=1}^n\mathbf 1\{z_i=k,\ d_i(n)=d\}}
     {\sum_{i=1}^n\mathbf 1\{z_i=k\}}
     \xrightarrow{\bbP}p_k(d).
    \end{equation}
    The ratio is defined as zero when its denominator vanishes. Moreover, $p_k(d)\sim \ell_kd^{-\frac{\kappa_k+1}{\kappa_k}}$ for some constant $\ell_k>0$, exhibiting a power-law decay.

    \item[(b)] If we denote $p(d)=\sum_{k=1}^K\pi_kp_k(d)$, then for every fixed $d\ge0$, 
    \begin{equation}
        \frac{1}{n} \sum_{i=1}^n\mathbf 1\{d_i(n)=d\}\xrightarrow{\bbP}p(d),
    \end{equation} 
    where $p(d)\sim \ell d^{-\frac{\kappa_{\max}+1}{\kappa_{\max}}}$ with $\kappa_{\max}=\max_{k\in[K]}\kappa_k$ and $\ell=\sum_{k:\kappa_k=\kappa_{\max}}\pi_k\ell_k>0$, also exhibiting a power-law decay.
\end{itemize}
\end{proposition}

Proposition~\ref{prop:power-law} shows that the block PA network is scale-free both within each individual community and at the network level. The vertex degree distribution in different communities may have different power-law exponents, while the overall tail probability is governed by the community with the largest degree-growth exponent.

\begin{proposition}\label{prop:Q-main}\label{prop:neighbor-degree-law}
Fix a vertex $j$ with $z_j=k$.
\begin{itemize}
\item[(a)] For any arriving vertex $i>n_0$ and $i>j$, $\bbP(z_i=a\mid i-j,z_j=k,\mathcal{G}_{i-1})=\frac{\pi_aB_{ak}}{(B\pi)_k}$ for all $a\in[K]$, which is denoted as $Q_{ka}$.

\item[(b)] For $a\in[K]$ and $d\ge 1$, let $\mathcal N_{j}(a, d)=\{i:i-j, z_i=a,\ d_i(n)=d\}$ denote the neighbors of vertex $j$ from community $a$ and of degree $d$. Then there exists a probability mass function $\gamma_{ka}$ on $\{0,1,\ldots\}$ such that for every fixed $d\ge0$, $\frac{|\mathcal N_{j}(a, d)|}{\sum_{r\ge 1}|\mathcal N_{j}(a, r)|} \xrightarrow{\bbP}\gamma_{ka}(d)$ and
\begin{equation}
    \frac{|\{i:i-j,\ d_i(n)=d\}|}{d_j(n)} = \frac{\sum_{a=1}^K|\mathcal N_{j}(a, d)|}{d_j(n)}\xrightarrow{\bbP}\sum_{a=1}^K Q_{ka}\gamma_{ka}(d).
\end{equation}
\end{itemize}

\end{proposition}

Proposition~\ref{prop:Q-main}(a) shows that given an edge between the arriving vertex and an earlier community-$k$ vertex, the community label of the arriving vertex follows the fixed distribution $Q_{k,\cdot}$, regardless of the existing vertex's degree, age, and the preceding growth history. Moreover, Proposition~\ref{prop:Q-main}(b) shows that the degree composition of a vertex's neighbors carries a distinct signal of the vertex's community membership, without requiring observation of the network's full growth history, which paves the basis for community recovery without observing the arrival order of the vertices in a block PA network.

\section{Hub community recovery}\label{sec:method-main}


In the block PA network without arrival order of the vertices, the only observation is a snapshot of the ultra-sparse terminal network $\mathcal G_n$, where many low-degree vertices carry very limited information about their community labels. Recovering community labels for these vertices is almost impossible. The following theorem formalizes the impossibility of consistent community recovery for all vertices in $\mathcal G_n$.


\begin{theorem}\label{thm:main-lower}
In the block PA network with $K\ge2$, there exists a constant
$c>0$ such that
\begin{equation}
 \liminf_{n\to\infty}\inf_{\widehat z}
 \E\left[\frac{1}{n}\min_{\varpi\in\mathfrak S_K}
 \sum_{i=1}^n\mathbf 1\{\widehat z_i\ne\varpi(z_i)\}
 \right]
 \ge c.
 \label{eq:main-lower}
\end{equation}
where $\mathfrak S_K$ denotes the permutation group on $[K]$.
\end{theorem}

Theorem~\ref{thm:main-lower} shows that there is at least a nonvanishing fraction of vertices whose community labels cannot be consistently recovered, regardless of what community detection methods are employed. It is also interesting to note that the lower bound in \eqref{eq:main-lower} continues to hold even when the arrival order of all vertices is available.

We now turn to recovering community labels for high-degree hubs in $H(\tau_n)=\{h:d_h(n)\ge\tau_n\}$ with $|H(\tau_n)| \ge K$ for some given threshold $\tau_n\ge1$. Let $A\in\{0,1\}^{n\times n}$ denote the adjacency matrix of the terminal network $\mathcal G_n$, where $A_{ij}=1$ if vertices $i$ and $j$ are connected and $A_{ij}=0$ otherwise. For each $h\in H(\tau_n)$, we collect all its neighbors ${\mathcal N}_h = \{v: A_{hv}=1\}$, and then split ${\mathcal N}_h$ into $D+1$ bins for a pre-specified integer $D$, based on whether each neighbor's degree $d_v(n)=d$ for $d \in [D]$ or $d_v(n) \ge D+1$. Further, let $C_h = (C_{h1},\ldots,C_{h,D+1})$ with $C_{hr}$ denoting the size of each bin, then $R_h=\frac{C_h}{d_h(n)}$ serves as the averaged neighbor-degree profile of hub $h$. 

It follows from Proposition \ref{prop:neighbor-degree-law} and Lemma~S16 that the averaged neighbor-degree profiles for hubs from the same community tend to concentrate together, while those from different communities tend to be well separated. This motivates us to cluster these hub profile vectors $R_h$ using the classical farthest-first traversal \citep{gonzalez1985clustering}. Specifically, let $h_1$ be the hub that maximizes $d_h(n)$ over $H(\tau_n)$. For $r=2,\ldots,K$, choose
\begin{equation}
 h_r\in\argmax_{h\in H(\tau_n)\setminus\{h_1,\ldots,h_{r-1}\}}
 \min_{1\le s<r}\|R_h-R_{h_s}\|_2.
 \label{eq:farthest-main}
\end{equation}
With $h_1,\ldots,h_k$, we assign each hub to the community with $\widehat z_h\in\argmin_{1\le r\le K}\|R_h-R_{h_r}\|_2$, where all ties are broken deterministically. 

Farthest-first traversal is particularly lightweight and only uses each vertex's degree, and remains efficient even for very large networks. This is in stark contrast to the prevalent spectral methods in network community detection, which requires matrix eigen-decomposition and some iterative clustering algorithms such as \(K\)-means. As for tuning parameters in the proposed method, the threshold $\tau_n$ determines the size of the hub set and can be chosen to grow polylogarithmically with $n$ in accordance with the results in Theorem \ref{thm:main-exact}, and \(D\) should be chosen to preserve separation between the population centers while avoiding excessively sparse bins. Proposition~6 shows that \(D=1\) is sufficient for population-level clustering, and thus in all the numerical experiments, we start with \(D=1\) and gradually increase the cutoff until the resulting clustering becomes stable.




\section{Statistical guarantees}\label{sec:theory-main}

This section establishes the statistical guarantees of the proposed method for hub community recovery in the block PA network. We first show that under some regularity condition the number of hubs in $H(\tau_n)$ diverges as long as $\tau_n$ does not diverge too fast, and in fact, each community contributes a diverging number of hubs in $H(\tau_n)$.

\begin{assumption}\label{ass:model-regularity}
Suppose all conditional edge probabilities in \eqref{eq:model-main} are uniformly bounded away from 1 over possible histories and label assignments.
\end{assumption}

Assumption~\ref{ass:model-regularity} is mild and assures that the block PA network is well defined, with a sufficient condition given in Lemma~S1.

\begin{proposition}\label{thm:main-scale}
Under Assumption~\ref{ass:model-regularity}, it holds true for each $k\in[K]$ that \\
(a) $|H(\tau_n)\cap\{z=k\}|\xrightarrow{\bbP}\infty$ if $\tau_n=o(n^{\kappa_k})$; \\
(b) $|H(\tau_n)\cap\{z=k\}|=O_{\bbP}(1)$ if $\tau_n\asymp n^{\kappa_k}$; \\
(c) $\bbP\{|H(\tau_n)\cap\{z=k\}|=0\}\rightarrow 1$ if $n^{\kappa_k}=o(\tau_n)$. \\
In particular, if $\tau_n=o(n^{\kappa_{\min}})$ with $\kappa_{\min}=\min_{k\in[K]}\kappa_k$, then $\min_{k\in[K]}|H(\tau_n)\cap\{z=k\}|\xrightarrow{\bbP}\infty$.
\end{proposition}


Proposition~\ref{thm:main-scale} gives a full picture of how each community contributes to the hubs in $H(\tau_n)$ as $\tau$ diverges. In particular, community $k$ contributes a diverging number of hubs in $H(\tau_n)$ if $\tau=o(n^{\kappa_k})$, whereas it completely disappears from $H(\tau_n)$ with probability tending to one if $\tau_n$ diverges at a faster order than $n^{\kappa_k}$. Moreover, it is shown in Appendix~S3 that the growth exponents $\kappa_k$ determines the proportion of each community in $H(\tau_n)$, and the proportions of communities with smaller $\kappa_k$ are asymptotically vanishing even when $\tau=o(n^{\kappa_k})$. This leads to imbalanced community sizes among the selected hubs and making community recovery more challenging in finite samples.

For a fixed integer cutoff $D\ge1$, define the binned probabilities $\Gamma_{ka}(d)=\gamma_{ka}(d)$ for $1\le d\le D$ and $\Gamma_{ka}(D+1)=\sum_{s>D}\gamma_{ka}(s)$, where $\gamma_{ka}$ is the probability mass function defined in Proposition~\ref{prop:neighbor-degree-law}. Let $m_k=(m_k(1),\ldots,m_k(D+1))^\trans$, with
\begin{equation}
 m_k(d)=\sum_{a=1}^KQ_{ka}\Gamma_{ka}(d),
 \label{eq:population-profile-main}
\end{equation}
which gives the population probabilities that the neighbor degree falls into each bin, and can be seen as the population counterpart of $R_h=C_h/d_h(n)$. Lemma~S16 implies $R_h$ can well approximate $m_{z_h}$ for appropriately chosen thresholds and sufficiently large $n$. Together with the separation assumption below, this guarantees exact hub community recovery by the farthest-point procedure, as established in Theorem~\ref{thm:main-exact}.

\begin{assumption}\label{ass:profile-separation}
The population probability vectors are separated in that
\begin{equation}
 \Delta_D:=\min_{k\ne\ell}\|m_k-m_\ell\|_2>0.
 \label{eq:separation-main}
\end{equation}
\end{assumption}

Assumption~\ref{ass:profile-separation} requires that the population centers of neighbor-degree profiles in each community be sufficiently different from each other, where the separation $\Delta_D$ is determined by $\pi$, $B$, and $\bdelta$. As shown in Proposition~6, Assumption~\ref{ass:profile-separation} is satisfied for all positive symmetric $B$ outside a Lebesgue-null set for fixed positive $\pi$ and $\bdelta$ and $D=1$. As increasing $D$ only refines the degree bins, separation at $D=1$ implies separation for every $D\ge1$, and thus Assumption~\ref{ass:profile-separation} holds for Lebesgue-almost every model parameter. The formal statements and proofs are deferred to Appendix B.

\begin{theorem}\label{thm:main-exact}\label{thm:hub-lower}
Suppose Assumptions~\ref{ass:model-regularity}-\ref{ass:profile-separation} hold and $\tau_n=o(n^{\kappa_{\min}})$. \\
(a) There exists a positive constant $\overline C$ such that if $\liminf_{n\to\infty}\tau_n/\log n> \overline C$, then the estimate $\widehat z_h$ in Section~\ref{sec:method-main} satisfies that
\begin{equation}
 \bbP \Big (\min_{\varpi\in\mathfrak S_K} \sum_{h\in H(\tau_n)}\mathbf 1\{\widehat z_h\ne\varpi(z_h)\}=0 \Big )
 \rightarrow 1.
 \label{eq:main-exact}
\end{equation}
(b) There exists another constant $\underline C \le \overline C$ such that if $\limsup_{n\to\infty}\tau_n/\log n<\underline C$, then for any positive integer $M$, it holds true that
\begin{equation}
 \inf_{\tilde z}\bbP\Big ( \min_{\varpi\in\mathfrak S_K}
 \sum_{h\in H(\tau_n)}\mathbf1\{\tilde z_h\ne\varpi(z_h)\}> M \Big ) \rightarrow 1,
 \label{eq:main-hub-lower}
\end{equation}
 where the infimum is taken over all estimators $\tilde z=(\tilde z_h)_{h\in H(\tau_n)}$, including those assuming the arrival order and all labels outside $H(\tau_n)$ are known.
\end{theorem}

Theorem~\ref{thm:main-exact}(a) establishes the asymptotic consistency of $\hat z_h$ in terms of exact community recovery for all hubs in $H(\tau_n)$, when $\tau_n / \log n$ is larger than a certain constant but $\tau_n$ does not diverge too fast. The latter requirement guarantees $\hat z_h$ can achieve exact community recovery for a diverging number of hubs in every community. In contrast, \citet{wang2026community} establishes exact community recovery under a planted-forest model for hubs with degrees of polynomial order of $n$, which is substantially larger than the logarithmic order as established in Theorem~\ref{thm:main-exact}(a). Furthermore, Theorem~\ref{thm:hub-lower}(b) shows that if $\tau_n/\log n$ is too small, the number of misclassified hubs diverges in probability for any estimator, which implies that the logarithmic order is necessary and sufficient for consistent hub community recovery.


\section{Numerical experiments}\label{sec:numerical}

This section investigates the numerical performance of the proposed method for block PA networks, and compares it against three other competitors, including the spectral clustering on ratios-of-eigenvectors [SCORE; \citealt{jin2015fast}], the regularized spectral clustering [RSC; \citealt{qin2013regularized}], and the selective pruning with anchor-based recovery [SPAR; \citealt{wang2026community}]. Note that our simulation involves large networks that cannot be handled by the original implementations of these methods, so we re-implemented SCORE using \texttt{SciPy} for sparse eigendecomposition and \texttt{scikit-learn} for $k$-means clustering. We also adapted the original code of SPAR to leverage sparse matrices, thereby substantially reducing memory requirements, and implemented RSC using the publicly available code at \url{https://github.com/karlrohe/regSpec}. For all the competing methods, tuning parameters are selected on the networks generated independently in each example and then held fixed during evaluation.

The performance of all methods is evaluated using accuracy (Acc), balanced accuracy (BA), and adjusted Rand index (ARI; \citealp{hubert1985comparing}). Acc measures the overall proportion of correctly classified hubs,
BA averages the community-specific proportions, giving equal
weight to both communities, and ARI measures pairwise agreement between the estimated and true community partitions, adjusting for chance agreement conditional on the sizes of both partitions, and is invariant to permutations of community labels.  Specifically, let $z_h$ and $\widehat z_h$ denote the true and estimated community labels of hub $h$, and let $H_k=\{h:z_h=k\}$, $\widehat H_k=\{h:\widehat z_h=k\}$ denote the true and estimated communities, then  
\begin{align*}
\mathrm{Acc}=\max_{\sigma\in\mathfrak S_K}\frac{1}{|H|}\sum_{h\in H}
  \mathbf{1}\{\sigma(\widehat z_h)=z_h\}, \  
\mathrm{BA}=\max_{\sigma\in\mathfrak S_K}
  \frac{1}{K}\sum_{k=1}^K\frac{1}{|H_k|}\sum_{h\in H_k}
  \mathbf{1}\{\sigma(\widehat z_h)=k\},
\end{align*}
and 
$$
\mathrm{ARI} =\frac{\mathrm{RI} - \mathrm{Expected \ RI} }{\max(\mathrm{RI}) - \mathrm{Expected \ RI} },
$$
with $\mathrm{RI} = \sum_{k=1}^K\sum_{\ell=1}^K\binom{|H_k\cap\widehat H_\ell|}{2}$, $\mathrm{Expected \ RI} = \frac{\left(\sum_{k=1}^K\binom{|H_k|}{2}\right)\left(\sum_{\ell=1}^K\binom{|\widehat H_\ell|}{2}\right)
}{\binom{|H|}{2}}$, and $\max(\mathrm{RI}) = \frac{1}{2}\Big(\sum_{k=1}^K\binom{|H_k|}{2}
+\sum_{\ell=1}^K\binom{|\widehat H_\ell|}{2}\Big)$.

\subsection{Simulation studies}\label{sec:simulation}

Three simulated examples are considered with different power-law exponents, which reflect varying heterogeneity of degree distribution in the simulated networks. Specifically, in the block PA networks, we fix $K=2$ and $\boldsymbol{\pi}=(0.95,0.05)$, and vary $B=s \left ( \begin{smallmatrix}0.5 & 1\\1 & 2
\end{smallmatrix} \right )$ and $\boldsymbol{\delta}=(a,a)$ with $(s,a)=(1.13,1.07)$, $(1.09,0.46)$ and $(1.00,0.01)$. This results in the block PA networks with degree-growth exponents $(\kappa_1,\kappa_2)=(0.25,0.50)$, $(0.33,0.65)$, and $(0.40,0.80)$, producing progressively heavier degree tails in simulated networks. 

\begin{figure}[!htp]
    \centering
    \includegraphics[width=6.8in]{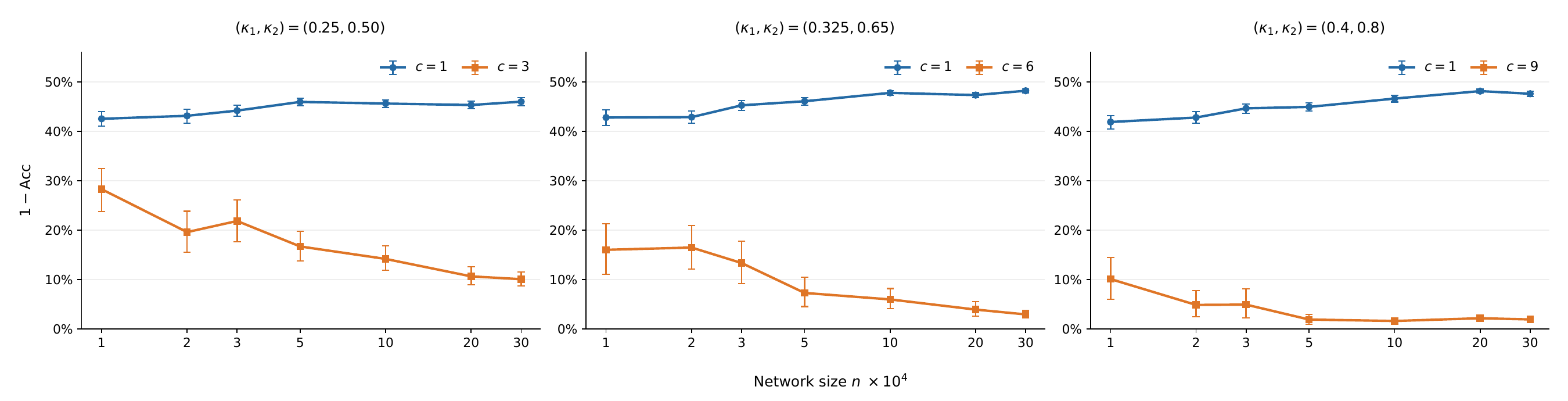}
    \caption{Community recovery performance of the proposed method with different thresholding values in the three simulated examples. Points represent the mean error rates over 50 replications, and short bars indicate pointwise 95\% bootstrap confidence intervals.}
    \label{fig:val_thm}
\end{figure}

We first validate the asymptotic behavior of the proposed method in Theorem~\ref{thm:main-exact} in these simulated examples. 
Specifically, we consider network that are generated from each example, with snapshots recorded sequentially at $n\in\{1, 2, 3, 5, 10, 20, 30\}\times10^4$. Also, we set $\tau_n=c\log n$ with various values of $c$ and apply the proposed method to the hub set $H(\tau_n)$ and evaluate its community recovery performance using $1-\mathrm{Acc}$, as showed in Figure~\ref{fig:val_thm}. It is evident that the community detection errors of the proposed method with larger value of $c$ decrease to zero as the network size increases, whereas it remains appreciable for smaller values of $c$. 


Next, we compare the performance of the proposed method, abbreviated as Block PA, with the other three competitors on the simulated examples, with snapshots of networks recorded sequentially at $n\in\{3\times10^5,10^6,3\times10^6\}$. Following \cite{wang2026community}, we select the $300$ highest-degree vertices at each snapshot, and evaluate community recovery performance for these vertices as the network grows within each trajectory. The averaged evaluation metrics over 50 replications of all the methods are reported in Tables \ref{tab:pa_hub_recovery_k1}-\ref{tab:pa_hub_recovery_k3}.

\begin{table}[!htb]
\centering
\small
\setlength{\tabcolsep}{4pt}
\caption{The averaged evaluation metrics over 50 replications of all the methods in the case of $(\kappa_1,\kappa_2)=(0.25,0.50)$ together with their standard deviations in parentheses. The last column reports mean in-memory fitting time in seconds.}
\label{tab:pa_hub_recovery_k1}
\begin{tabular}{llcccr}
\hline
$n$ & Method & ARI & BA (\%) & Acc (\%) & Time (s) \\
\hline
$3\times10^5$
& Block PA & 0.1833 (0.1357)  & 61.25 (6.16) & 77.30 (5.16) & 0.0007 \\
& SCORE    & 0.0003 (0.0059)  & 52.63 (2.16) & 52.33 (1.95) & 2.08 \\
& RSC      & -0.0082 (0.0088) & 50.51 (0.46) & 71.63 (2.52) & 44.06 \\
& SPAR     & -0.0011 (0.0199) & 53.17 (2.10) & 57.14 (4.95) & 2.65 \\
\hline
$10^6$
& Block PA & 0.4973 (0.1673)  & 72.10 (6.31) & 91.72 (4.12) & 0.0017 \\
& SCORE    & 0.0019 (0.0049)  & 53.86 (2.63) & 53.76 (5.14) & 7.26 \\
& RSC      & -0.0147 (0.0107) & 50.59 (0.35) & 85.63 (1.72) & 170.69 \\
& SPAR     & 0.0028 (0.0238)  & 53.91 (2.80) & 62.06 (8.13) & 14.02 \\
\hline
$3\times10^6$
& Block PA & 0.7183 (0.1927)  & 82.34 (8.97) & 97.47 (2.70) & 0.0041 \\
& SCORE    & 0.0013 (0.0041)  & 55.78 (3.84) & 54.06 (6.15) & 23.24 \\
& RSC      & -0.0192 (0.0105) & 50.74 (0.37) & 93.05 (1.37) & 596.04 \\
& SPAR     & 0.0043 (0.0251)  & 55.46 (5.02) & 63.04 (9.17) & 58.63 \\
\hline
\end{tabular}
\end{table}

\begin{table}[!htb]
\centering
\small
\setlength{\tabcolsep}{4pt}
\caption{The averaged evaluation metrics over 50 replications of all the methods in the case of $(\kappa_1,\kappa_2)=(0.325,0.65)$ together with their standard deviations in parentheses. The last column reports mean in-memory fitting time in seconds.}
\label{tab:pa_hub_recovery_k2}
\begin{tabular}{llcccr}
\hline
$n$ & Method & ARI & BA (\%) & Acc (\%) & Time (s) \\
\hline
$3\times10^5$
& Block PA & 0.3250 (0.1208)  & 67.47 (6.14) & 82.43 (3.77) & 0.0007 \\
& SCORE    & 0.0021 (0.0067)  & 53.56 (2.33) & 53.27 (2.04) & 1.93 \\
& RSC      & -0.0086 (0.0059) & 50.49 (0.33) & 72.75 (2.27) & 46.58 \\
& SPAR     & -0.0032 (0.0195) & 53.42 (2.53) & 56.25 (4.18) & 3.27 \\
\hline
$10^6$
& Block PA & 0.6819 (0.0885)  & 80.73 (5.15) & 95.11 (1.33) & 0.0020 \\
& SCORE    & 0.0018 (0.0078)  & 54.42 (3.12) & 53.25 (3.08) & 6.70 \\
& RSC      & -0.0154 (0.0068) & 50.56 (0.27) & 86.78 (1.88) & 186.73 \\
& SPAR     & 0.0039 (0.0251)  & 53.91 (3.60) & 61.95 (7.50) & 19.54 \\
\hline
$3\times10^6$
& Block PA & 0.9254 (0.0728)  & 94.52 (5.45) & 99.43 (0.53) & 0.0053 \\
& SCORE    & 0.0001 (0.0057)  & 54.94 (4.33) & 55.27 (4.23) & 22.70 \\
& RSC      & -0.0237 (0.0069) & 50.90 (0.32) & 93.36 (1.56) & 663.73 \\
& SPAR     & 0.0010 (0.0133)  & 54.34 (4.06) & 61.29 (7.48) & 91.95 \\
\hline
\end{tabular}
\end{table}

\begin{table}[!htb]
\centering
\small
\setlength{\tabcolsep}{4pt}
\caption{The averaged evaluation metrics over 50 replications of all the methods in the case of $(\kappa_1,\kappa_2)=(0.4,0.8)$ together with their standard deviations in parentheses. The last column reports mean in-memory fitting time in seconds.}
\label{tab:pa_hub_recovery_k3}
\begin{tabular}{llcccr}
\hline
$n$ & Method & ARI & BA (\%) & Acc (\%) & Time (s) \\
\hline
$3\times10^5$
& Block PA & 0.4269 (0.0994)  & 73.00 (4.88) & 85.03 (3.29) & 0.0009 \\
& SCORE    & 0.0148 (0.0196)  & 53.02 (2.20) & 60.99 (2.95) & 1.98 \\
& RSC      & -0.0665 (0.0176) & 58.28 (4.15) & 60.32 (5.50) & 44.86 \\
& SPAR     & 0.0004 (0.0154)  & 52.23 (1.94) & 57.19 (5.47) & 4.60 \\
\hline
$10^6$
& Block PA & 0.8023 (0.0974)  & 87.93 (5.66) & 96.63 (1.68) & 0.0024 \\
& SCORE    & 0.0298 (0.0332)  & 53.86 (2.82) & 72.39 (3.20) & 7.17 \\
& RSC      & -0.0603 (0.0468) & 67.01 (5.47) & 59.49 (5.84) & 165.19 \\
& SPAR     & -0.0016 (0.0143) & 53.64 (2.53) & 58.51 (6.73) & 28.09 \\
\hline
$3\times10^6$
& Block PA & 0.9775 (0.0467)  & 98.28 (3.34) & 99.81 (0.39) & 0.0069 \\
& SCORE    & 0.0334 (0.0445)  & 55.41 (4.23) & 80.69 (4.51) & 24.30 \\
& RSC      & 0.0726 (0.0608)  & 81.40 (4.91) & 65.57 (8.44) & 539.02 \\
& SPAR     & -0.0021 (0.0153) & 54.94 (3.41) & 58.58 (6.28) & 139.84 \\
\hline
\end{tabular}
\end{table}

Evidently, the proposed method attains the highest mean ARI, Acc, and BA in all scenarios, suggesting its superior performance in hub community recovery. Within each example, the performance of the proposed method gets better as network size increases, which is consistent with the statistical guarantees in Theorem \ref{thm:main-exact}. Note that at each fixed network size, the proposed method also performs better under the heavier-tailed degree configurations, possibly due to the fact that the selected hubs tend to accumulate more neighbors, yielding more accurate estimation of neighbor degree profiles. In contrast, the performance of all other competitors does not show a similar pattern, indicating that they may have difficulty capturing the community structure in networks with heavy-tailed degree configurations. It is also interesting to remark that the proposed method achieves this superior performance with substantially less computational costs, with less than 0.01 second of in-memory time for analyzing a large network with $n=3\times10^6$ vertices.

\subsection{GitHub social network}

We now apply the proposed method to analyze the GitHub Social Network dataset \citep{rozemberczki2021multi}, available at the Stanford SNAP repository \href{https://snap.stanford.edu/data/github-social.html}{https://snap.stanford.edu/data/github-social.html}.  Collected through the GitHub API in June 2019, the network contains $n=37{,}700$ developers and $|\mathcal E_n|=289{,}003$ undirected edges.
Developers are included if they have starred at least ten repositories,
and two developers are connected if they follow each other.
The network is ultra-sparse, with an average degree of $15.33$ and an edge
density of $2|\mathcal E_n|/\{n(n-1)\}=4.07\times10^{-4}$. Binary developer-type labels, derived from users' job titles, distinguish web developers from machine-learning developers.

We first examine whether the network's degree distribution exhibits
a power-law upper tail. To this end, we apply the
Clauset--Shalizi--Newman (CSN) procedure \citep{clauset2009power}
to fit and assess the discrete power-law model,
\[
\bbP(D=d\mid D\geq d_{\min})
=
\frac{d^{-\gamma}}{\zeta(\gamma,d_{\min})},\mbox{ for any }  d\ge d_{\min},
\]
where $D$ denotes vertex degree, $\gamma>1$ is the power-law exponent,
and $\zeta(\gamma,d_{\min})=\sum_{r=d_{\min}}^\infty r^{-\gamma}$
is the Hurwitz zeta function. Here, $\gamma$ is estimated by maximum likelihood estimate, while $k_{\min}$ is selected by minimizing the Kolmogorov-Smirnov (KS) distance between the empirical tail distribution and the fitted power-law distribution. This yields $\widehat{k}_{\min}=56$ and $\widehat{\gamma}=2.549$.
The fitted tail contains $1630$ vertices, accounting for $4.32\%$ of the network, and spans degrees from $56$ to $9458$.

\begin{figure}[!htb]
  \centering
  \includegraphics[width=0.6\linewidth]{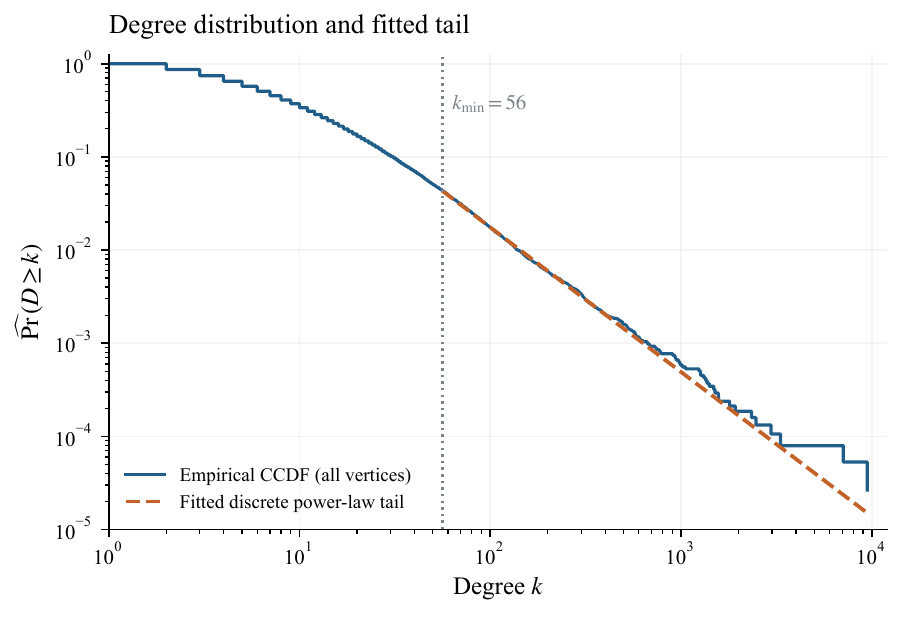}
  \caption{Degree distribution of the GitHub Developers network, as showed via empirical CCDF and fitted discrete power-law tail, scaled by the observed tail fraction. The vertical dotted line marks the selected
  cutoff $\widehat k_{\min}=56$.}
  \label{fig:github_powerlaw}
\end{figure}

Figure~\ref{fig:github_powerlaw}(a) shows close agreement between the empirical complementary cumulative distribution function (CCDF)
and the fitted power-law CCDF. Following the CSN procedure, a semiparametric bootstrap with $4999$ replicates yields a $p$-value of $0.327$,
indicating no significant departure from the fitted power-law tail under the bootstrap model. These results support a power-law description of the degree tail.

We next compare the four competing methods for hub community recovery using developer-type labels as ground truth. We set $K=2$ and evaluate all methods on the same hub sets $H_m$, consisting of the $m$ highest-degree vertices, for $m$ between $100$ and $4000$. We use $D=2$ for the proposed method, while the other three methods use the recommended default tuning parameters in the original papers. 

\begin{figure}[!htb]
  \centering
  \includegraphics[width=\linewidth]{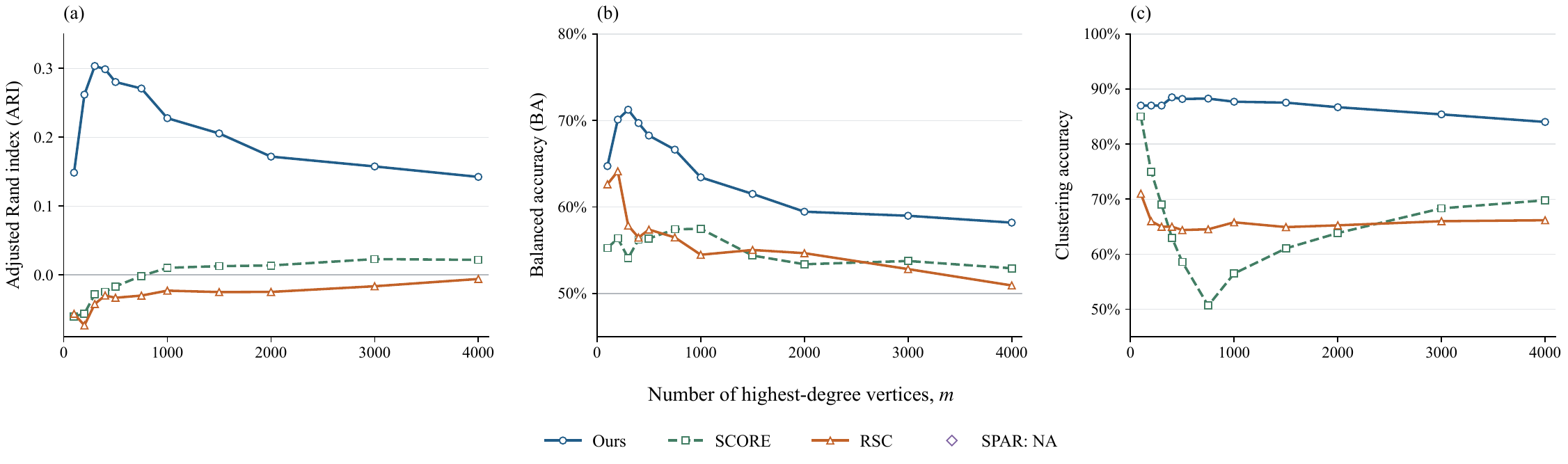}
  \caption{Hub community recovery on the $m$ highest-degree vertices of the GitHub Developers network, with (a) adjusted Rand index (ARI), (b) balanced accuracy (BA), and (c) clustering accuracy. }
  \label{fig:github_hub_ari}
\end{figure}

Figure~\ref{fig:github_hub_ari} compares the recovery performance of the competing methods in terms of ARI, BA, and accuracy as $m$ increases. The proposed method consistently outperforms the other methods across all scenarios. Notably, all three recovery metrics for the proposed method initially increase and then decrease as $m$ grows. The initial improvement may be due to the inclusion of more vertices from the minority community, resulting in a more balanced hub set and less sensitive to a few individual vertices, whereas the subsequent decrement may result from the inclusion of lower-degree vertices, which provide less reliable information about community membership. SPAR fails to produce a clustering output, and thus its results are reported as NA. SCORE and RSC perform substantially worse than the proposed method across all three metrics, confirming the advantage of the proposed method in recovering the community structure in the GitHub Social Network dataset. Although SCORE achieves relatively high accuracy for small values of $m$, its ARI remains close to zero, and its BA remains low throughout, suggesting its limited recovery of the minority community.

\section{Summary}\label{sec:summary}

This paper developed a framework for community recovery in block preferential-attachment networks when only the final network snapshot is observed, and vertex arrival order is unavailable. The proposed model yields power-law degree distributions with potentially different exponents across communities. Exploiting the community information encoded in neighbors' degrees, we introduced an efficient hub community recovery method based on empirical neighbor-degree profiles, without requiring the arrival order or estimation of model parameters. Theoretical results establish generic separation of the population profiles and simultaneous exact recovery of hubs above a sufficiently large logarithmic degree threshold. Complementary lower bounds show that this threshold is optimal in order, while consistent community recovery over the entire network
is information-theoretically impossible.  Numerical experiments on simulated networks and the GitHub Developers network demonstrate the effectiveness of the proposed method for hub community recovery. Potential extensions include developing richer neighborhood statistics for community recovery and investigating the robustness of the proposed method under more general network growth mechanisms.

\section*{Acknowledgment}
OpenAI Codex (GPT-6) is used for manuscript revision and coding assistance. This research is supported in part by HK RGC Grants GRF-14306523, GRF-14303424, GRF-14302925, and CUHK Startup Grant 4937091.

\bibliographystyle{chicago}
\bibliography{references}
\end{document}